\documentclass[10pt,letterpaper]{article}
\usepackage[T1]{fontenc}
\usepackage{times}
\usepackage{natbib}
\setcitestyle{authoryear,round,citesep={;},aysep={,},yysep={;}}

\usepackage{amsmath,amsfonts,bm}

\def\eqref#1{equation~\ref{#1}}

\def\1{\bm{1}}

\DeclareMathAlphabet{\mathsfit}{\encodingdefault}{\sfdefault}{m}{sl}
\SetMathAlphabet{\mathsfit}{bold}{\encodingdefault}{\sfdefault}{bx}{n}

\usepackage{booktabs,algorithm,algorithmic,siunitx,makecell,multirow,graphicx,caption}
\usepackage{xcolor}
\usepackage{hyperref}
\usepackage{modefold}
\hypersetup{
  pdftitle={MoDeFold: Modal-Degradation Joint Unfolding for All-in-One Medical Image Restoration},
  pdfauthor={Ping Chen, Xiangming Wang, Yuxiang Jiang, Yungeng Liu, Yongyong Chen, Jie Liu, Jingyong Su, Haijin Zeng},
  colorlinks=true,linkcolor=Ocean,citecolor=Ocean,urlcolor=Ocean,bookmarksnumbered=true}
\begin{document}
\thispagestyle{venueMD}

\begin{summaryMD}
\begin{frontmatterMD}
\titleMD{MoDeFold: Modal-Degradation Joint Unfolding\\for All-in-One Medical Image Restoration}
\authorsMD{Ping Chen$^{1,*}$\quad Xiangming Wang$^{1,*}$\quad Yuxiang Jiang$^1$\quad Yungeng Liu$^1$\\[2pt]
Yongyong Chen$^{1,\dagger}$\quad Jie Liu$^1$\quad Jingyong Su$^1$\quad Haijin Zeng$^{1,\dagger}$}
{\normalsize $^{1}$Harbin Institute of Technology, Shenzhen\par}
\end{frontmatterMD}

\begin{abstractMD}
All-in-one medical image restoration (MedIR) seeks a single model for heterogeneous, modality-coupled degradations, including k-space undersampling, low-dose noise, and limited-photon degradation.
Existing Deep Unfolding Networks (DUNs) do not fully account for the interaction between modality-dependent content and heterogeneous degradations within a shared restoration pipeline.
Across modalities, differences in tissue contrast and appearance are further mixed with corruption, making reliable content representations difficult to obtain.
We propose \textbf{Mo}dal-\textbf{De}gradation un\textbf{Fold}ing (MoDeFold), a unified unfolding framework that reconciles divergent modality and degradation distributions for all-in-one MedIR.
MoDeFold models modality-dependent content and modal-degradation embedding as complementary priors for a shared unfolding process.
Our core insight is to use the modal-degradation prior to enhance modality-specific content features, then combine the enhanced features with the modal-degradation prior to jointly control the unfolding process. A multi-scale vector-quantized autoencoder supplies content features supervised by clean-code references, a Modal-Degradation Embedder trained with contrastive learning provides the joint prior, and embedding-conditioned modulation and fusion connect the two.
Experiments demonstrate that MoDeFold outperforms baselines in all-in-one restoration, achieving an improvement of 1.126 dB in average PSNR, with consistent gains under single-task setting.
\end{abstractMD}
\par\vspace{5pt}
{\itshape Keywords: Medical image restoration, Deep unfolding, Contrastive learning, Vector quantization\par}
\vspace{10pt}
{\hypersetup{urlcolor=Accent}\noindent
\href{https://github.com/cipi666/MoDeFold}{\textcolor{Ink}{\faGithub}}\enspace
\textbf{Code Repository:} \href{https://github.com/cipi666/MoDeFold}{https://github.com/cipi666/MoDeFold}\par
\vspace{2pt}
\noindent\textcolor{Ink}{\faEnvelope}\enspace
\textbf{Contact:} \href{mailto:YongyongChen.cn@gmail.com}{YongyongChen.cn@gmail.com},\quad
\href{mailto:haijin.zeng2018@gmail.com}{haijin.zeng2018@gmail.com}\par}
\vspace{5pt}
{\small\color{Slate}$^{*}$Equal contribution.\qquad $^{\dagger}$Corresponding authors.\par}
\end{summaryMD}

\section{Introduction}
\label{sec:intro}

All-in-one medical image restoration (MedIR)~\citep{DBLP:conf/miccai/YangCQZZZWX24} aims to reconstruct high-quality (HQ) images from low-quality (LQ) observations across modalities such as magnetic resonance imaging (MRI)~\citep{wang2023inversesr3dbrainmri}, computed tomography (CT)~\citep{Li_2025}, and positron emission tomography (PET)~\citep{jang2023spach}. Improving image quality is important for reliable interpretation and clinical diagnosis. A common formulation is
\begin{figure}[t]
\centering
  \includegraphics[width=1.0\linewidth]{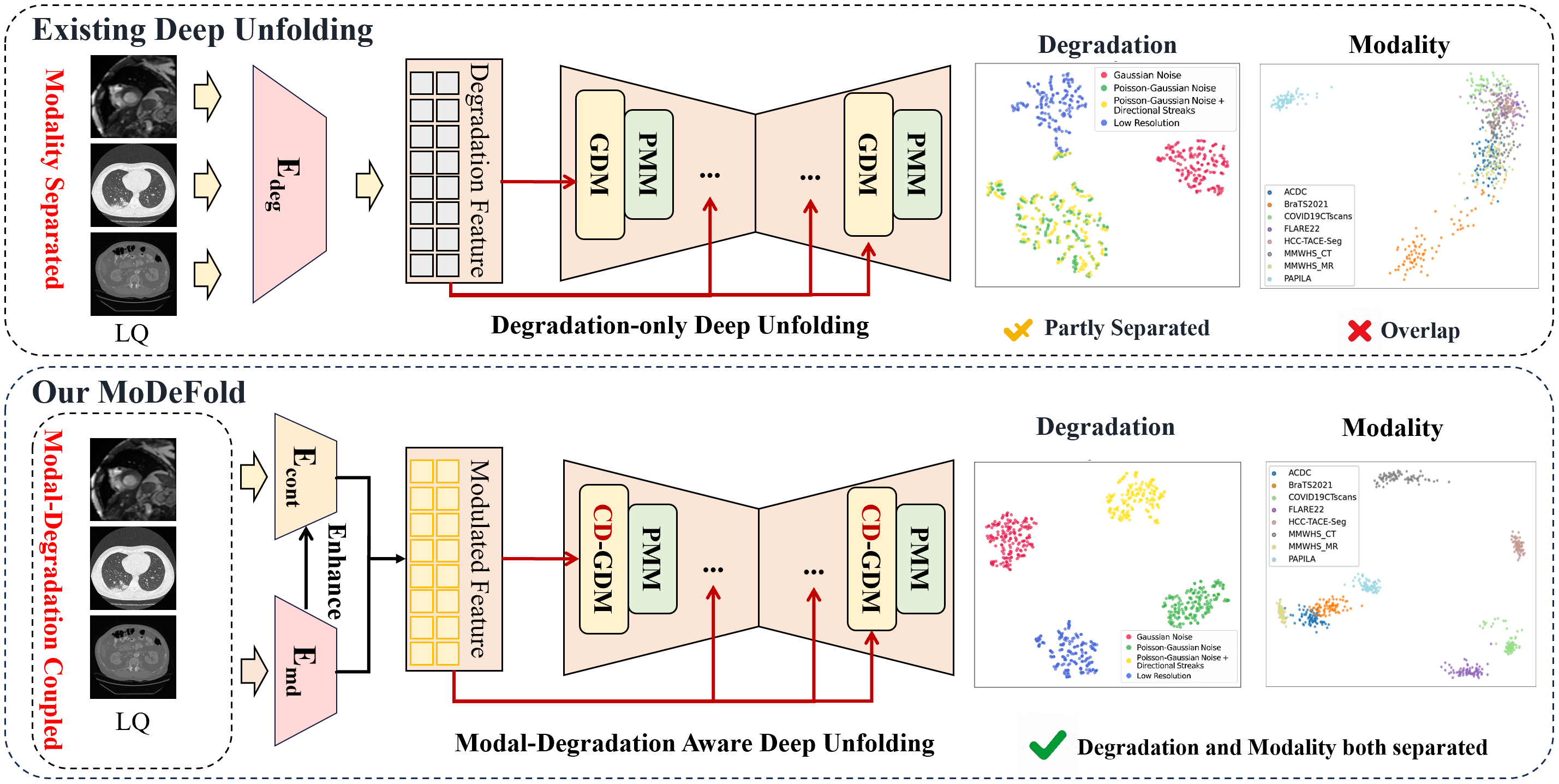} 
  \caption{\textbf{Motivation of MoDeFold.} All-in-one restoration must preserve modality-dependent anatomy while removing heterogeneous degradations. The right-hand projections are colored by degradation or dataset; the eight datasets and four degradation labels are detailed in Appendix~\ref{sec:supp_degradation_settings}. Degradation-oriented unfolding shows partial degradation separation and dataset overlap (top). MoDeFold enhances clean-code-aligned content features with a modal-degradation embedding and fuses both to guide shared unfolding, producing clearer grouping (bottom).}
  \label{fig:overall_motivation}
\end{figure}

\begin{equation}
\label{eqn-1}
y = \Phi x + n,
\end{equation}
where $x$ is the clean image, $y$ is the degraded observation, $\Phi$ denotes an imaging-related degradation operator, and $n$ represents measurement uncertainty. Both the operator and the statistics of the uncertainty vary with the imaging and acquisition setting.

Single-task MedIR methods can achieve strong performance by specializing to a particular degradation. Clinical workflows, however, involve heterogeneous settings, including k-space undersampling in MRI, low-dose noise in CT, and limited-photon degradation in PET. An all-in-one model must restore these observations using a shared network. Existing approaches range from model-based methods~\citep{chen2020compressivemrfingerprintingreconstruction,zhang2020deep,Mou2022DGUNet} to deep learning methods~\citep{ronneberger2015unetconvolutionalnetworksbiomedical,wang2023ctformer,yang2024amir} and Deep Unfolding Networks (DUNs)~\citep{admm-net,vlunet2025}. DUNs turn iterative solvers, such as Proximal Gradient Descent (PGD)~\citep{beck2009fast}, into trainable stages that combine an observation-driven update with a learned image prior. For the linear model in Eq.~(\ref{eqn-1}), a PGD step takes the form
\begin{equation}
\label{eqn-2}
z^{(k)}
=
x^{(k-1)}
-
\rho\Phi^{T}\bigl(\Phi x^{(k-1)}-y\bigr),
\end{equation}
\begin{equation}
\label{eqn-3}
x^{(k)}
=
\mathop{\arg\min}\limits_x
\frac{1}{2}\|x-z^{(k)}\|_2^2
+
\rho\lambda\Psi(x),
\end{equation}
where $k$ denotes the iteration, $\rho$ is the step size, and $\Psi$ is an image-prior regularizer~\citep{chang2020weighted}. The Gradient Descent Module (GDM) implements the observation-driven update in Eq.~(\ref{eqn-2}), while the Proximal Mapping Module (PMM) refines its intermediate estimate $z^{(k)}$.

The difficulty in extending this structure to all-in-one MedIR is that \emph{both modules become coupled to the degradation}. The GDM depends explicitly on $\Phi$: changing the sampling pattern or corruption process changes the residual and the correction required at each stage. The PMM is coupled to the same process through its input. Because $z^{(k)}$ is produced by the GDM, the artifacts and uncertainty remaining in $z^{(k)}$ also depend on the degradation. When the two modules are trained together, the PMM can therefore learn to remove the residual patterns produced by particular GDM updates rather than learning a prior that transfers equally well across settings. Sharing an unfolding architecture alone does not remove this coupling; a change in degradation can affect both the direction of the observation-driven update and the type of refinement needed afterward.

Medical data add a second source of ambiguity. Imaging modality and degradation are often correlated through their acquisition processes, while clean MRI, CT, and PET images differ in contrast, intensity statistics, and anatomical appearance. Consequently, features extracted from an LQ observation mix cues about the underlying content with cues about how it was corrupted. A condition learned mainly from degradation may provide insufficient guidance about which structures should be preserved, whereas content features extracted directly from the LQ image may retain artifacts as if they were anatomy. In a shared DUN, these ambiguous cues can lead to unsuitable updates across tasks, leaving residual corruption or suppressing subtle structures. Conventional operator-specific unfolding~\citep{DBLP:conf/nips/Yang0LX16,DBLP:conf/cvpr/ZhangG18,DBLP:conf/cvpr/ZhangGT20} and more flexible learned or degradation-conditioned updates~\citep{Mou2022DGUNet,vlunet2025} do not by themselves resolve how clean, modality-dependent content should guide the degradation-sensitive modules.

To address this problem, we propose \textbf{Mo}dal-\textbf{De}gradation un\textbf{Fold}ing (MoDeFold), a unified framework for all-in-one MedIR. \textbf{Our core insight is to explicitly learn both modality and degradation through dual contrastive supervision, and use this joint representation to modulate the structural content prior for restoration guidance.} As illustrated in Fig.~\ref{fig:overall_motivation}, a Modal-Degradation Embedder applies modality-based and degradation-based contrastive objectives to a shared embedding, capturing imaging characteristics and corruption cues. This embedding modulates modality-specific content features learned by a multi-scale vector-quantized autoencoder (VQVAE) under clean-code supervision. The enhanced content features and joint embedding are then fused to guide unfolding updates, connecting modality--degradation discrimination with structure-aware restoration.

The contributions of this paper are summarized as follows:
\begin{itemize}
    \item We propose MoDeFold, a unified unfolding framework in which content and modal-degradation priors jointly guide all-in-one MedIR.
    \item We learn complementary priors using a multi-scale VQVAE with clean-code alignment and a Modal-Degradation Embedder trained with contrastive learning.
    \item We use the modal-degradation prior to enhance modality-specific content features before fusing the two representations to control the shared unfolding process.
    \item Experiments under single-task and all-in-one protocols demonstrate strong restoration performance, and ablations verify the contribution of each component.
\end{itemize}

\section{Related Works}

\subsection{Deep Unfolding Networks for Image Restoration}

Deep unfolding networks turn iterative reconstruction algorithms into trainable networks. Early methods such as ADMM-Net~\citep{DBLP:conf/nips/Yang0LX16} and ISTA-Net~\citep{DBLP:conf/cvpr/ZhangG18} retain the structure of the underlying solver while learning reconstruction transforms and regularization. USRNet~\citep{DBLP:conf/cvpr/ZhangGT20} extends this approach to super-resolution with different blur kernels, scale factors, and noise levels. Incorporating the forward model gives these networks a direct connection to the measurement process, although applying them to a new imaging setting requires a suitable operator specification. Subsequent work has made unfolding less dependent on a prescribed operator. DGUNet~\citep{Mou2022DGUNet} learns gradient estimation and proximal mapping for a range of restoration tasks. VLU-Net~\citep{vlunet2025} further uses CLIP-derived degradation representations to guide all-in-one unfolding. Deep LoRA-Unfolding Networks (LoRun)~\citep{DBLP:journals/tip/WangZSCZSC26} focus on differences between unfolding stages, sharing a pretrained denoiser and adapting its PMMs with stage-specific low-rank modules. This reduces parameter duplication while allowing different denoising behavior along the reconstruction trajectory. These advances make unfolding more flexible, but medical restoration also involves changes in the clean-image distribution across modalities. MoDeFold uses the modal-degradation embedding to modulate modality-specific content features learned against clean quantized references, then fuses both representations to control unfolding.

\subsection{All-in-One Medical Image Restoration}

Medical restoration methods such as SwinMR~\citep{swinmr}, SDAUT~\citep{sdaut}, CTformer~\citep{wang2023ctformer}, DASMamba~\citep{DBLP:conf/miccai/ChanSHW25}, A-DPS~\citep{DBLP:conf/iclr/AaliDLKDT25}, Di-Fusion~\citep{DBLP:conf/iclr/WuKJZ25}, Corruption2Self~\citep{DBLP:conf/iclr/TuSL25} and Restore-RWKV~\citep{DBLP:journals/titb/YangLZZWX26} improve image fidelity and anatomical detail in task-specific restoration settings. However, effective architectures for individual tasks do not by themselves provide joint modeling of modality-dependent content and degradation in an all-in-one model. Such modeling must distinguish changes in anatomical appearance from corruption while accommodating different degradations within the same modality. DRMC~\citep{yang2023drmc} explores dynamic routing for multi-center PET synthesis, allowing a generalist model to accommodate data from different centers. AMIR~\citep{yang2024amir} extends task-adaptive processing to MRI, CT, and PET through spatial and channel routing. TAT~\citep{DBLP:conf/miccai/YangZYLWX25} further introduces task-specific weight generation and adaptive loss balancing to reduce interference and uneven optimization across tasks. Together, these methods show the value of adapting shared computation to heterogeneous medical data. Their main emphasis is on where and how tasks share processing, rather than learning content representations against explicit clean-image references. DiffCode~\citep{DBLP:conf/miccai/ChenYHZWZX25} and VQPET~\citep{DBLP:journals/tmi/ChenYZZZZWZX26} takes a different approach by constructing a task-adaptive codebook bank of HQ features. It uses latent diffusion to refine the retrieval of these priors and compensate for information lost in degraded images. This brings clean-content guidance into all-in-one MedIR and is closely related to our motivation. MoDeFold instead uses the modal-degradation embedding to adjust content queries before quantization and aligns their representations with paired clean codes. The enhanced content features then combine with the modal-degradation embedding to jointly control the unfolding process.

\section{Methods}

\begin{figure*}[t]
  \centering
  \includegraphics[width=1\textwidth]{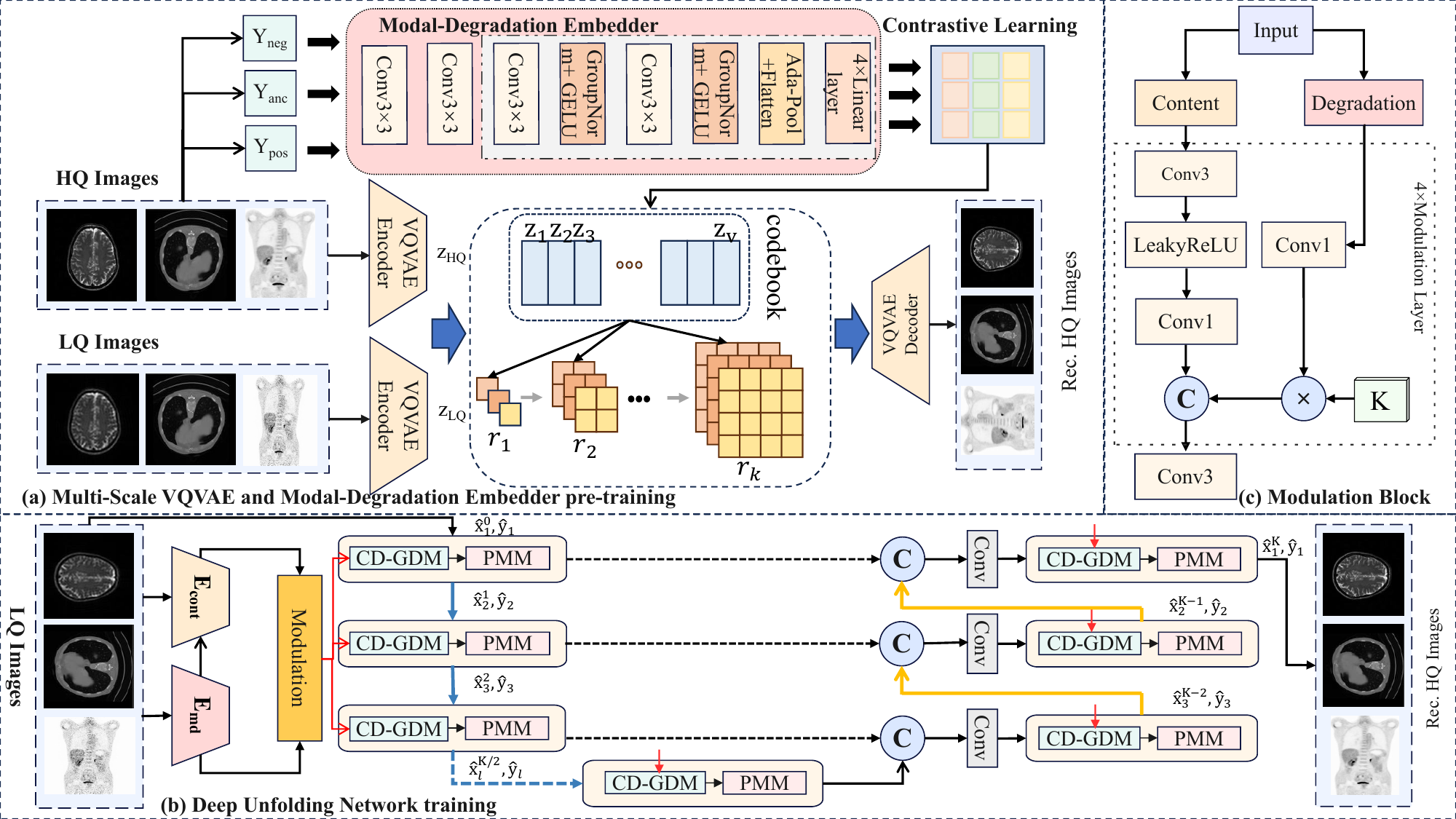}
  \caption{Overview of MoDeFold. (a) Modal-Degradation Embedder pretraining and embedding-conditioned modulation of modality-specific VQVAE features. (b) Hierarchical unfolding controlled by the joint prior. (c) Fusion of the enhanced content features and modal-degradation prior.}
  \label{fig:overview}
\end{figure*}

\subsection{Unified Modal-Degradation Unfolding Framework}
\label{sec:problem_formulation}

Building on the observation model in Eq.(\ref{eqn-1}), all-in-one MedIR must account for both modality-dependent content and heterogeneous corruption. We use the modal-degradation prior to modulate modality-specific content features, then fuse the two representations to condition the shared unfolding process,
\begin{equation}
\label{eqn:z}
g=E_{\mathrm{md}}(y),\qquad
c=E_{\mathrm{cont}}(y;m,g),\qquad
p=\mathcal{M}(c,g).
\end{equation}
Here, $y$ is the degraded observation and $m$ its modality label. $E_{\mathrm{md}}$ produces the joint modal-degradation embedding $g$, while $E_{\mathrm{cont}}$ extracts spatial content features $c$ conditioned on $m$ and $g$ and supervised by clean-code references. The fusion module $\mathcal{M}$ combines both into the unfolding condition $p$.

As shown in Fig.~\ref{fig:overview}(c), fusion $\mathcal{M}$ uses $g$ to generate channel-wise scales and shifts that modulate spatial content features, then transforms and aggregates them into $p$. This makes unfolding control sensitive to both the corruption to remove and the anatomical structures to preserve, rather than conditioning on either prior alone. With $p$ fixed for each observation, we express restoration as
\begin{equation}
\label{eqn:map}
\hat{x}=\arg\min_x\;\frac{1}{2}\|\Phi(x;p)-y\|_2^2+\lambda\Psi(x;p).
\end{equation}
where the first term is a learned observation-fidelity surrogate rather than an explicit modality-specific physical forward model, and $\Psi$ represents the image prior. Following the PGD structure in Eqs.(\ref{eqn-2}--\ref{eqn-3}), we learn the conditional updates
\begin{equation}
\label{eq:conditional_unfolding}
\begin{aligned}
z^{(k)} &= x^{(k-1)}-\rho_k\mathcal{B}_k
\bigl(\Phi_k(x^{(k-1)};p)-y\bigr),
x^{(k)} = \mathcal{P}_k(z^{(k)}).
\end{aligned}
\end{equation}
Here, $\mathcal{B}_k$ maps the observation-feature residual into an estimate-space correction, scaled by the learned step size $\rho_k$. CD-GDM performs this correction under $p$, and the PMM $\mathcal{P}_k$ refines $z^{(k)}$. Since $\mathcal{B}_k$ is learned independently of $\Phi_k$, the update is PGD-inspired. Its MDTA implementation and stage details are given in Appendix~\ref{sec:supp_unfolding}.

\subsection{Modal-Degradation Embedder}
\label{sec:degradation_prior}

Medical observations vary in both modality-dependent appearance and degradation characteristics: CT images may contain low-dose noise or streak artifacts, while CT depicts bone with high attenuation and MRI provides richer soft-tissue contrast. We therefore introduce a Modal-Degradation Embedder ($E_{\mathrm{md}}$) to learn a joint representation for restoration conditioning through modality--degradation dual contrastive learning. Given a mixed-modality mini-batch $\{(y_i,m_i,d_i)\}_{i=1}^{B}$, where $m_i$ and $d_i$ denote the source modality and degradation label, we define two positive sets for anchor $y_i$: $P_m(i)=\{j\ne i:m_j=m_i\}$ and $P_d(i)=\{j\ne i:d_j=d_i\}$. The modality objective associates same-modality observations across available degradations, while the degradation objective associates same-degradation observations across available modalities. Samples with a different corresponding label serve as negatives. Both objectives act on the shared token $g_i=E_{\mathrm{md}}(y_i)$, normalized as $v_i=g_i/\lVert g_i\rVert_2$. For each relation $r\in\{m,d\}$, we optimize
\begin{equation}
\label{eq:degradation_contrast}
\mathcal{L}_{\mathrm{con}}^{r}
=
-\frac{1}{|I_r|}
\sum\limits_{i\in I_r}
\frac{1}{|P_r(i)|}
\sum\limits_{j\in P_r(i)}
\log
\frac{
    \exp\!\left(v_i^\top v_j/\tau\right)
}{
    \displaystyle
    \sum\limits_{\substack{a=1, a\ne i}}^{B}
    \exp\!\left(v_i^\top v_a/\tau\right)
},
\end{equation}
where $I_r=\{i:|P_r(i)|>0\}$ contains anchors with at least one positive, and $\tau$ is the temperature. The denominator includes all non-anchor samples; the loss is set to zero if $I_r$ is empty. An auxiliary degradation-classification loss further reinforces category discrimination. The embedder is pretrained using a weighted combination of the modality contrastive, degradation contrastive, and auxiliary classification losses, with implementation details provided in Appendix~\ref{sec:supp_extractor}.

For restoration, we retain the continuous token $g=E_{\mathrm{md}}(y)$ rather than a predicted class, using it for content modulation and fusion to provide image-dependent unfolding guidance.

\subsection{Modal-Degradation-Conditioned Content Priors}
\label{sec:content_prior}

Clean medical images differ in tissue contrast and appearance across modalities, while degradation further obscures their structural cues. The multi-scale VQVAE ($E_{cont}$) addresses these two sources of variation separately. A lightweight modality-specific residual adapter maps encoder features into a shared content space. We then apply embedding-conditioned modulation to enhance these features before they query the pretrained multi-scale codebook~\citep{oord2018neuraldiscreterepresentationlearning,qu2025visual}:
\begin{equation}
\label{eq:content_condition}
h_m=E(y)+A_m(E(y)),\qquad
c=(1+\gamma(g))\odot h_m+\beta(g).
\end{equation}
Here, $A_m$ accommodates modality-level statistics, while the channel-wise affine coefficients $\gamma(g)$ and $\beta(g)$ adapt the query to the observed corruption. This avoids treating every modality--degradation combination as an independent content domain.

The shared codebook $\mathcal{Z}=\{Z_1,\ldots,Z_V\}$ contains $D$-dimensional latent embeddings. At scale $k$, the latent residual is quantized on an $n_k\times n_k$ grid, yielding indices $r_k\in\{1,\ldots,V\}^{n_k^2}$ and retrieved features $F_k=\mathcal{Z}[r_k]\in\mathbb{R}^{n_k^2\times D}$. The sequence $(F_1,\ldots,F_K)$ captures coarse spatial organization followed by finer residual variations in boundaries and texture. Reshaping, spatial alignment, and residual accumulation produce the quantized feature map $Q(c)$, rather than a global code vector.

We supervise the modulated features using the paired clean image. Let $h_m^x$ denote its feature from the same modality adapter without embedding-conditioned modulation. The quantized maps are aligned through
\begin{equation}
\label{eq:clean_code_alignment}
\mathcal{L}_{\mathrm{align}}
=\|Q(c)-\operatorname{sg}[Q(h_m^x)]\|_1.
\end{equation}
Stop-gradient prevents the alignment loss from pulling the clean target toward the degraded view. Together with reconstruction and VQ objectives, this alignment encourages the conditioned feature to recover clean content using the multi-scale code references.

At inference, the continuous feature $c$ carries clean-code supervision into restoration and is fused with $g$ to form $p=\mathcal{M}(c,g)$ (Fig.~\ref{fig:overview}(c)). Thus, clean-content alignment and joint embedding learning shape the same unfolding condition. Implementation details are provided in Appendices~\ref{sec:supp_extractor}, \ref{sec:supp_vqvae}, and~\ref{sec:supp_unfolding}.

\begin{figure*}[t]
    \centering
    \includegraphics[width=\textwidth]{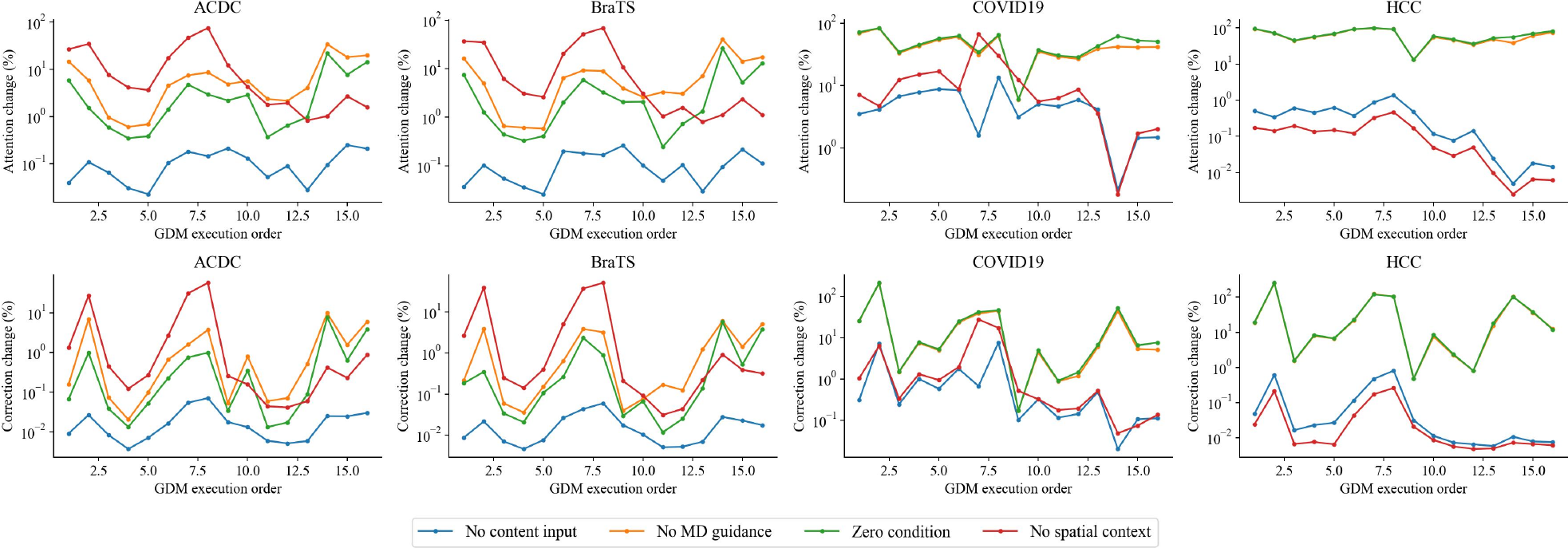}
    \caption{
    \textbf{Prior-guided unfolding.}
    Content and modal-degradation guidance influence both
    channel attention and unfolding corrections, with effects
    that vary across layers and examples.
    }
    \label{fig:prior_attention_probe}
\end{figure*}

\paragraph{Effect of prior conditioning on unfolding.}
Fig.~\ref{fig:prior_attention_probe} compares four interventions: removing content input, disabling modal-degradation guidance, zeroing the fused condition, and removing spatial context (detailed in Appendix~\ref{sec:supp_unfolding}). With layer inputs fixed, the horizontal axis indexes 16 GDMs, and the vertical axis reports relative changes (\%) from full fusion in attention (top) and corrections (bottom). For example, for COVID19, removing modal-degradation guidance changes attention and corrections by 43.56\% and 26.42\% on average, versus 5.03\% and 1.31\% without content input. Both priors therefore control attention and the resulting updates, with stronger modal-degradation influence in this example. These changes measure conditioning sensitivity, not restoration gains.

\section{Experiments}
\label{sec:experiments}

\subsection{Datasets}
Our main benchmark evaluates restoration across modalities and degradation conditions using ACDC (cardiac MRI)~\citep{bernard2018deep}, BraTS2021 (brain MRI)~\citep{baid2021rsna}, COVID19CTscans (thoracic CT)~\citep{ma2021towards}, and HCC-TACE-Seg (abdominal CT)~\citep{moawad2021hcc}, distributed through IMed-361M~\cite{DBLP:conf/cvpr/ChengF0WLWLYCLS25}. MRI inputs undergo Fourier-domain truncation combined with bicubic resampling. CT inputs receive Poisson--Gaussian noise, with stronger noise and additional directional streaks for HCC-TACE-Seg. For prior pretraining only, we additionally include FLARE22~\citep{DBLP:conf/miccai/2022flare}, MMWHS-MR and MMWHS-CT~\citep{zhuang2016multi}, and PAPILA~\citep{kovacs2020papila}, yielding eight datasets for learning $E_{cont}$ and $E_{md}$. The training/validation/test ratio is 7:1:2; only training partitions are used for prior pretraining, content adaptation, and unfolding. Preparation and degradation simulation are detailed in Appendix~\ref{sec:supp_degradation_settings}.
We also evaluate on the datasets adopted by AMIR~\cite{yang2024amir}, covering MRI super-resolution~\citep{ixi_dataset}, CT denoising~\citep{mccollough2017AAPM}, and PET synthesis.

\subsection{Experimental Settings}
We train a separate all-in-one model on each benchmark. For one-by-one training, an independent model is trained for each dataset on our benchmark, and for each of the three tasks on AMIR. On our benchmark, $E_{md}$ and $E_{cont}$ are pretrained for 50 epochs each on the eight-dataset collection using modality--degradation contrastive learning and clean-code-aligned content learning, respectively. This stage covers the four degradation categories illustrated in Fig.~\ref{fig:overall_motivation}: Gaussian noise, Poisson--Gaussian noise, Poisson--Gaussian noise with directional streaks, and low resolution. Subsequent end-to-end unfolding training uses only ACDC, BraTS2021, COVID19CTscans and HCC-TACE-Seg with three degradation settings--MRI low resolution, CT low-dose noise, and CT low-dose noise with streaks, for up to 300,000 updates with AdamW.

On our benchmark, all-in-one baselines are Restormer~\citep{zamir2022restormer}, Restore-RWKV~\citep{DBLP:journals/titb/YangLZZWX26}, DASMamba~\citep{DBLP:conf/miccai/ChanSHW25}, AirNet~\citep{li2022airnet}, PromptIR~\citep{potlapalli2306promptir}, AMIR~\citep{yang2024amir}, VLU-Net~\citep{vlunet2025}, TAT~\citep{DBLP:conf/miccai/YangZYLWX25}, and R2R~\citep{Wang_2026_CVPR}. The one-by-one comparison uses Restormer and Restore-RWKV for both modalities, DASMamba and MSM~\citep{park2026measurement} for MRI, and RISE-MAR~\citep{DBLP:journals/tmi/MaLLHZZLS25} and FIND-Net~\citep{DBLP:conf/miccai/TasharofiFQTM25} for CT. On the AMIR benchmark, the all-in-one comparison includes Restormer, Spach Transformer~\citep{jang2023spach}, DRMC~\citep{yang2023drmc}, Restore-RWKV, AirNet, PromptIR, AMIR, MoCE-IR~\citep{moceir}, VLU-Net, and TAT. Its one-by-one baselines are DAGAN~\citep{yang2017dagan}, SwinMR~\citep{swinmr}, SDAUT~\citep{sdaut}, MambaIR~\citep{guo2024mambair}, and PGASR~\citep{DBLP:conf/miccai/LuoTY25} for MRI; EDCNN~\citep{redcnn}, DML\_CT~\citep{DBLP:conf/miccai/JungLYY22}, CTformer~\citep{wang2023ctformer}, DenoMamba~\citep{ozturk2024denomamba}, and MRED-Net~\citep{DBLP:journals/eswa/LiuSCZLWCWLZG26} for CT; and DCNN~\citep{redcnn}, CycleWGAN~\citep{ni2022cycle}, ARGAN~\citep{luo2022argan}, DRMC, and VLU-Net for PET.

\subsection{All-in-One Restoration}
Tables~\ref{tab:ours_all_in_one} and~\ref{all-in-one} report all-in-one restoration on our main benchmark and the AMIR benchmark, respectively. On our benchmark, MoDeFold achieves average PSNR and SSIM of 34.8163 dB and 0.9118, exceeding R2R by 3.34\% and DASMamba by 3.09\%, respectively, relative to the strongest competing averages. Its PSNR exceeds the best competing results on HCC-TACE-Seg and BraTS2021 by 2.75\% and 2.09\%, respectively. ACDC SSIM also exceeds DASMamba by 0.42\%, although COVID19CTscans PSNR remains 5.51\% below VLU-Net. On the AMIR benchmark, MoDeFold has a small numerical average PSNR gain of approximately 0.05 dB over TAT. We do not claim statistical significance over TAT without repeated baseline runs. AMIR associates its three tasks with MRI, CT, and PET, respectively; our four-dataset benchmark additionally tests distinct anatomy across two MRI datasets and noise and streak conditions across two CT datasets.

\begin{figure*}[t]
\centering
\includegraphics[width=\textwidth]{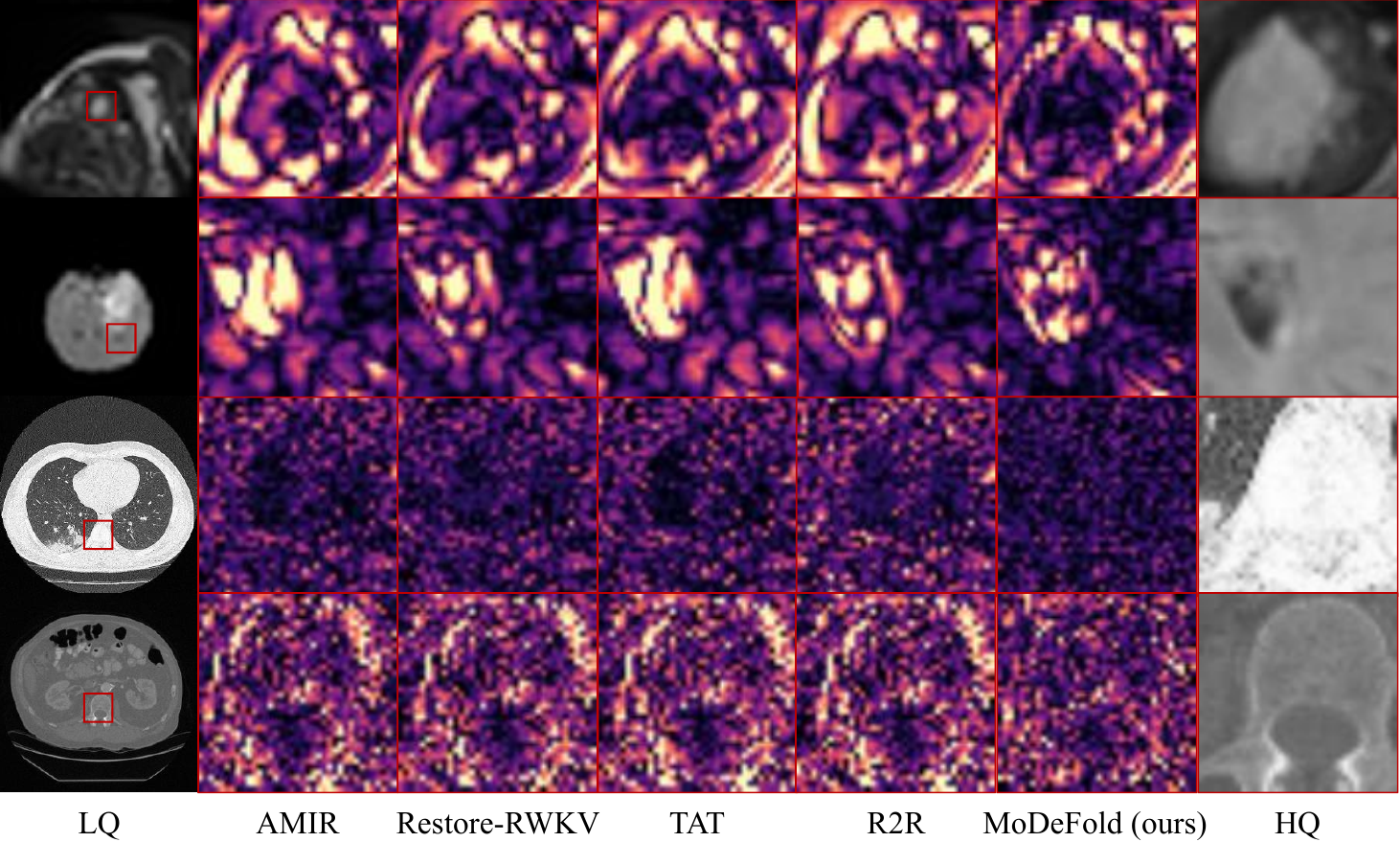}%
\caption{Visual comparison on our benchmark. MRI results and CT results as absolute error maps, where darker colors indicate smaller errors.}
\label{fig:visual}
\end{figure*}

\begin{figure*}[t]
\centering
\includegraphics[width=\textwidth]{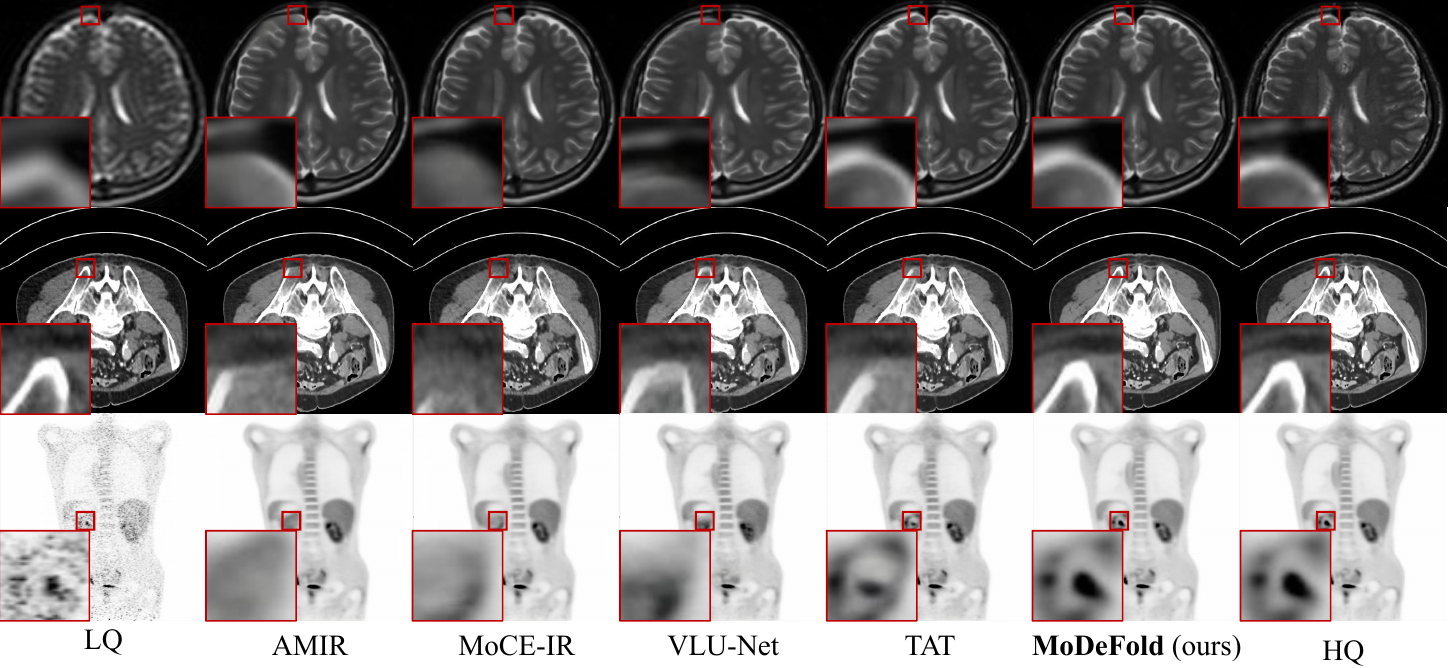}
\caption{AMIR visual comparison for MRI, CT, and PET. Full images are shown with marked regions and magnified details alongside HQ references.}
\label{fig:visual_amir}
\end{figure*}

Fig.~\ref{fig:visual} compares MRI and CT absolute error maps against HQ references, with darker regions indicating smaller errors. MoDeFold reduces residual errors while retaining anatomical structure. Fig.~\ref{fig:visual_amir} shows full AMIR images with marked regions and enlarged details for MRI super-resolution, CT denoising, and PET synthesis.

\begin{table*}[t]
\centering
\caption{All-in-one restoration on our benchmark. Original Paradigm denotes the setting for which each method was originally designed. Best and second-best results are bolded and underlined.}
\label{tab:ours_all_in_one}
\renewcommand{\arraystretch}{1.1}
\setlength{\tabcolsep}{3pt}
\resizebox{\textwidth}{!}{
\begin{tabular}{clcc*{10}{c}}
\toprule
\multirow{2}{*}{Original Paradigm} & \multirow{2}{*}{Method} & \multirow{2}{*}{Param.} & \multirow{2}{*}{Reference} &
\multicolumn{2}{c}{ACDC} & \multicolumn{2}{c}{COVID19CTscans} &
\multicolumn{2}{c}{HCC-TACE-Seg} & \multicolumn{2}{c}{BraTS2021} & \multicolumn{2}{c}{Average}\\
\cmidrule(lr){5-6}\cmidrule(lr){7-8}\cmidrule(lr){9-10}\cmidrule(lr){11-12}\cmidrule(lr){13-14}
 & & & & PSNR$\uparrow$ & SSIM$\uparrow$ & PSNR$\uparrow$ & SSIM$\uparrow$ & PSNR$\uparrow$ & SSIM$\uparrow$ & PSNR$\uparrow$ & SSIM$\uparrow$ & PSNR$\uparrow$ & SSIM$\uparrow$\\
\midrule
\multirow[c]{3}{*}{Task-Specific} & Restormer & 26M & CVPR 2022 & 24.6970 & 0.6919 & 30.6683 & 0.8714 & 40.5314 & 0.9599 & 28.5701 & 0.8837 & 31.1167 & 0.8517 \\
 & Restore-RWKV & 28M & JBHI 2026 & \underline{26.4272} & 0.7773 & 31.3859 & 0.9132 & 40.1901 & 0.9214 & 29.1601 & 0.8892 & 31.7908 & 0.8753 \\
 & DASMamba & 27M & MICCAI 2025 & 26.3650 & \underline{0.7798} & 32.3760 & 0.9161 & 40.9213 & 0.9528 & 29.1747 & 0.8891 & 32.2093 & \underline{0.8845} \\
\midrule
\multirow[c]{7}{*}{All-in-One} & AirNet & 9M & CVPR 2022 & 24.2286 & 0.6703 & 35.4095 & \underline{0.9640} & 36.9141 & 0.9571 & 28.6947 & 0.8823 & 31.3117 & 0.8684 \\
 & PromptIR & 33M & NeurIPS 2023 & 24.3568 & 0.6634 & 35.1940 & 0.8755 & 38.5289 & 0.9495 & 29.1270 & 0.8755 & 31.8017 & 0.8410 \\
 & AMIR & 24M & MICCAI 2024 & 24.6732 & 0.6921 & 30.0948 & 0.8492 & 40.4505 & 0.9642 & 27.5235 & 0.8746 & 30.6855 & 0.8450 \\
 & VLU-Net & 35M & CVPR 2025 & 24.3075 & 0.6921 & \textbf{38.1786} & 0.9421 & 40.6964 & 0.9529 & 29.1109 & 0.8800 & 33.0734 & 0.8668 \\
 & TAT & 42M & MICCAI 2025 & 25.6111 & 0.6897 & 33.8687 & 0.8718 & 41.2228 & \underline{0.9683} & 28.6242 & 0.8838 & 32.3317 & 0.8534 \\
 & R2R & 30M & CVPR 2026 & 26.2389 & 0.7008 & 34.8370 & 0.9499 & \underline{43.1277} & 0.9673 & \underline{30.5578} & \underline{0.9058} & \underline{33.6904} & 0.8810 \\
 & \textbf{MoDeFold} & 49M & Ours & \textbf{27.6824} & \textbf{0.7831} & \underline{36.0758} & \textbf{0.9700} & \textbf{44.3118} & \textbf{0.9829} & \textbf{31.1950} & \textbf{0.9112} & \textbf{34.8163} & \textbf{0.9118} \\
\bottomrule
\end{tabular}
}
\end{table*}

\begin{table*}[t]
\centering
\caption{All-in-One restoration on the AMIR benchmark. Original Paradigm denotes the setting for which each method was originally designed. Best and second-best results are bolded and underlined.}
\label{all-in-one}
\renewcommand{\arraystretch}{1.1}
\setlength{\tabcolsep}{3pt}
\resizebox{\textwidth}{!}{
\begin{tabular}{clcc*{12}{c}}
\toprule
\multirow{2}{*}{Original Paradigm} & \multirow{2}{*}{Method} & \multirow{2}{*}{Param.} & \multirow{2}{*}{Reference} &
\multicolumn{3}{c}{MRI Super-Resolution} & \multicolumn{3}{c}{CT Denoising} &
\multicolumn{3}{c}{PET Synthesis} & \multicolumn{3}{c}{Average}\\
\cmidrule(lr){5-7}\cmidrule(lr){8-10}\cmidrule(lr){11-13}\cmidrule(lr){14-16}
 & & & & PSNR$\uparrow$ & SSIM$\uparrow$ & RMSE$\downarrow$ & PSNR$\uparrow$ & SSIM$\uparrow$ & RMSE$\downarrow$ & PSNR$\uparrow$ & SSIM$\uparrow$ & RMSE$\downarrow$ & PSNR$\uparrow$ & SSIM$\uparrow$ & RMSE$\downarrow$\\
\midrule
\multirow[c]{4}{*}{Task-Specific} & Restormer & 26M & CVPR 2022 & 31.72 & 0.9362 & 30.05 & 33.61 & 0.9177 & 8.53 & 37.14 & 0.9473 & 0.09 & 34.16 & 0.9337 & 12.89 \\
 & Spach Transformer & 13M & TMI 2023 & 31.18 & 0.9290 & 31.83 & 33.47 & 0.9155 & 8.67 & 37.05 & 0.9445 & 0.09 & 33.90 & 0.9297 & 13.53 \\
 & DRMC & 0.5M & MICCAI 2023 & 29.55 & 0.9032 & 38.17 & 33.28 & 0.9153 & 8.87 & 36.19 & 0.9376 & 0.10 & 33.01 & 0.9187 & 15.71 \\
 & Restore-RWKV & 28M & JBHI 2026 & 32.10 & \underline{0.9408} & 28.95 & 33.74 & 0.9189 & 8.41 & 37.32 & 0.9479 & 0.09 & 34.39 & \underline{0.9359} & 12.48 \\
\midrule
\multirow[c]{7}{*}{All-in-One} & AirNet & 9M & CVPR 2022 & 31.09 & 0.9316 & 33.11 & 33.24 & 0.9142 & 8.98 & 37.14 & 0.9442 & \textbf{0.085} & 33.82 & 0.9300 & 14.06 \\
 & PromptIR & 33M & NeurIPS 2023 & 30.51 & 0.9244 & 31.84 & 33.33 & 0.9159 & 8.81 & 36.62 & 0.9406 & 0.092 & 33.49 & 0.9270 & 13.58 \\
 & AMIR & 24M & MICCAI 2024 & 32.03 & 0.9396 & 29.10 & 33.70 & 0.9182 & 8.45 & 37.12 & 0.9475 & 0.088 & 34.28 & 0.9351 & 12.55 \\
 & MoCE-IR & 25M & CVPR 2025 & 31.38 & 0.9309 & 31.25 & 33.58 & 0.9172 & 8.56 & 37.15 & 0.9354 & {0.086} & 34.04 & 0.9278 & 13.30 \\
 & VLU-Net & 35M & CVPR 2025 & 31.18 & 0.9289 & 32.85 & 33.35 & 0.9162 & 8.63 & \underline{37.33} & 0.9471 & \textbf{0.085} & 33.95 & 0.9307 & 13.86 \\
 & TAT & 42M & MICCAI 2025 & \underline{32.10} & 0.9402 & \underline{28.91} & \underline{33.80} & \underline{0.9192} & \underline{8.36} & 37.28 & \underline{0.9480} & \underline{0.086} & \underline{34.39} & {0.9358} & \underline{12.45} \\
 & \textbf{MoDeFold} & 49M & Ours & \textbf{32.14} & \textbf{0.9441} & \textbf{26.05} & \textbf{33.81} & \textbf{0.9196} & \textbf{8.27} & \textbf{37.38} & \textbf{0.9481} & \textbf{0.085} & \textbf{34.44} & \textbf{0.9373} & \textbf{11.47} \\
\bottomrule
\end{tabular}
}
\end{table*}

\subsection{One-by-One Restoration}
MoDeFold achieves the highest PSNR and SSIM on all four datasets under dataset-specific training (Table~\ref{tab:ours_one_by_one}); AMIR results appear in Appendix Table~\ref{sigletask}. PSNR gains over the strongest baselines are 2.02\% on ACDC, 3.74\% on COVID19CTscans, 1.92\% on HCC-TACE-Seg, and 1.60\% on BraTS2021. Specialization improves PSNR over all-in-one training on both CT datasets and BraTS2021, but reduces it by 3.64\% on ACDC, indicating dataset-dependent benefits.

\begin{table*}[t]
\centering
\caption{One-by-one restoration on our benchmark. A separate model is trained for each dataset and degradation setting. Best and second-best results are bolded and underlined, respectively.}
\label{tab:ours_one_by_one}
\renewcommand{\arraystretch}{1.1}
\setlength{\tabcolsep}{3pt}
\resizebox{\textwidth}{!}{
\begin{tabular}{lcc lcc lcc lcc}
\toprule
\multirow{2}{*}{Method} & \multicolumn{2}{c}{ACDC} &
\multirow{2}{*}{Method} & \multicolumn{2}{c}{COVID19CTscans} &
\multirow{2}{*}{Method} & \multicolumn{2}{c}{HCC-TACE-Seg} &
\multirow{2}{*}{Method} & \multicolumn{2}{c}{BraTS2021}\\
\cmidrule(lr){2-3}\cmidrule(lr){5-6}\cmidrule(lr){8-9}\cmidrule(lr){11-12}
 & PSNR$\uparrow$ & SSIM$\uparrow$ & & PSNR$\uparrow$ & SSIM$\uparrow$ & & PSNR$\uparrow$ & SSIM$\uparrow$ & & PSNR$\uparrow$ & SSIM$\uparrow$\\
\midrule
Restormer & 24.3689 & 0.6810 & Restormer & 32.9750 & 0.9624 & Restormer & 41.3564 & 0.9708 & Restormer & 29.7004 & 0.8752 \\
Restore-RWKV & 24.2654 & 0.6795 & Restore-RWKV & 33.0018 & 0.9263 & Restore-RWKV & 41.0371 & 0.9650 & Restore-RWKV & 28.8889 & 0.8853 \\
DASMamba & 24.3992 & 0.6831 & RISE-MAR & 32.8688 & 0.9261 & RISE-MAR & 41.7291 & 0.9621 & DASMamba & 28.9329 & 0.8868 \\
MSM & \underline{26.1487} & \underline{0.7235} & FIND-Net & \underline{34.8435} & \underline{0.9687} & FIND-Net & \underline{43.9742} & \underline{0.9795} & MSM & \underline{30.9981} & \underline{0.9124} \\
\midrule
\textbf{MoDeFold} & \textbf{26.6756} & \textbf{0.7556} & \textbf{MoDeFold} & \textbf{36.1481} & \textbf{0.9703} & \textbf{MoDeFold} & \textbf{44.8193} & \textbf{0.9842} & \textbf{MoDeFold} & \textbf{31.4941} & \textbf{0.9141} \\
\bottomrule
\end{tabular}
}
\end{table*}

\subsection{Ablation Study}
We evaluate prior guidance and representation learning in Table~\ref{tab:prior_ablation}. All variants use the same data splits, backbone, and stage schedules, with the relevant stages retrained. Frequency decomposition remains unchanged here; its separate capacity ablation appears in Appendix~\ref{sec:supp_frequency_ablation}.

\begin{table*}[t]
\centering
\caption{Ablation of prior guidance and representation learning on our benchmark. All variants use all-in-one restoration. Best results in each column are bolded.}
\label{tab:prior_ablation}
\renewcommand{\arraystretch}{1.1}
\setlength{\tabcolsep}{3pt}
\resizebox{\textwidth}{!}{
\begin{tabular}{l*{10}{c}}
\toprule
\multirow{2}{*}{Variant} & \multicolumn{2}{c}{ACDC} & \multicolumn{2}{c}{COVID19CTscans} &
\multicolumn{2}{c}{HCC-TACE-Seg} & \multicolumn{2}{c}{BraTS2021} & \multicolumn{2}{c}{Average}\\
\cmidrule(lr){2-3}\cmidrule(lr){4-5}\cmidrule(lr){6-7}\cmidrule(lr){8-9}\cmidrule(lr){10-11}
 & PSNR$\uparrow$ & SSIM$\uparrow$ & PSNR$\uparrow$ & SSIM$\uparrow$ & PSNR$\uparrow$ & SSIM$\uparrow$ & PSNR$\uparrow$ & SSIM$\uparrow$ & PSNR$\uparrow$ & SSIM$\uparrow$\\
\midrule
\textbf{MoDeFold (Full)} & \textbf{27.6824} & \textbf{0.7831} & \textbf{36.0758} & \textbf{0.9700} & \textbf{44.3118} & \textbf{0.9829} & 31.1950 & 0.9112 & \textbf{34.8163} & \textbf{0.9118} \\
\midrule
w/o Content Guidance & 25.7342 & 0.7221 & 35.1387 & 0.9442 & 43.7953 & 0.9632 & 30.1264 & 0.8997 & 33.6987 & 0.8823 \\
w/o Modal-Degradation Guidance & 25.4072 & 0.7037 & 34.3776 & 0.9223 & 43.4895 & 0.9529 & 30.0018 & 0.8796 & 33.3190 & 0.8646 \\
w/o Both Priors & 24.4578 & 0.6799 & 29.7971 & 0.8409 & 41.0467 & 0.9511 & 29.0614 & 0.8872 & 31.0908 & 0.8398 \\
\midrule
Late Conditioning Only & 25.5412 & 0.7013 & 32.1482 & 0.8967 & 42.1242 & 0.9582 & 29.5127 & 0.8994 & 32.3316 & 0.8639 \\
Early Modulation Only & 25.8173 & 0.7233 & 34.6871 & 0.9279 & 43.7893 & 0.9542 & 30.4312 & 0.8989 & 33.6812 & 0.8761 \\
w/o Contrastive Learning & 26.3154 & 0.7154 & 34.9742 & 0.9381 & 43.8119 & 0.9701 & 31.4176 & 0.9134 & 34.1298 & 0.8843 \\
Modality Contrast Only & 24.6321 & 0.6781 & 29.8014 & 0.8414 & 40.9318 & 0.9521 & 31.1950 & 0.9112 & 31.6401 & 0.8457 \\
Degradation Contrast Only & 26.2012 & 0.7042 & 34.6892 & 0.9211 & 42.6194 & 0.9693 & 31.1849 & 0.9113 & 33.6737 & 0.8765 \\
w/o Clean-Code Alignment & 26.3775 & 0.7413 & 34.8765 & 0.9372 & 43.6614 & 0.9802 & \textbf{31.4772} & \textbf{0.9136} & 34.0982 & 0.8931 \\
Continuous Alignment & 26.3114 & 0.7402 & 34.7512 & 0.9354 & 43.6124 & 0.9700 & 30.9807 & 0.9121 & 33.9139 & 0.8894 \\
\bottomrule
\end{tabular}
}
\end{table*}

\emph{w/o Content Guidance} zeros the content input to fusion while retaining modal-degradation guidance and VQVAE supervision. \emph{w/o Modal-Degradation Guidance} disables token-based content modulation and zeros the embedding supplied to fusion. \emph{w/o Both Priors} supplies a zero unfolding condition. \emph{Late Conditioning Only} bypasses pre-quantization content modulation but retains the token in downstream fusion. \emph{w/o Contrastive Learning} removes supervised contrastive pretraining while retaining degradation classification. \emph{Early Modulation Only} retains token-based content modulation but removes $g$ from fusion. \emph{Modality Contrast Only} and \emph{Degradation Contrast Only} retain one contrastive relation each, with the same auxiliary classifier. \emph{w/o Clean-Code Alignment} removes paired quantized-feature alignment while retaining reconstruction and VQ objectives. \emph{Continuous Alignment} uses continuous clean-feature alignment instead of quantized alignment and removes the VQ loss during content adaptation.

\textbf{Prior guidance.}
Removing both priors reduces average PSNR by 10.70\% and SSIM by 7.90\% relative to the full model. Removing content or modal-degradation guidance alone lowers average PSNR by 3.21\% and 4.30\%, respectively. Both sources therefore contribute to the shared restoration condition. The larger loss without modal-degradation guidance is consistent with the need to adapt correction to different corruption patterns, while the loss without content guidance shows that modal-degradation embeddings alone do not provide sufficient structural guidance.

\textbf{Embedding-conditioned content modulation.}
The clearest evidence for our core insight comes from \emph{Late Conditioning Only}. Although the joint embedding still reaches the fusion block, average PSNR drops by 7.14\% and SSIM by 5.25\% relative to the full model. The decrease is particularly pronounced on COVID19CTscans, where PSNR decreases by 10.89\%. This supports modulating modality-specific content features with the modal-degradation prior before fusing the two representations for joint unfolding control. Removing contrastive learning reduces average PSNR and SSIM by 1.97\% and 3.02\%; removing clean-code alignment reduces them by 2.06\% and 2.05\%. These results support the contribution of contrastive supervision and clean-reference alignment to restoration. Early modulation alone reaches 33.6812 dB, versus 32.3316 dB for late conditioning alone; combining both reaches 34.8163 dB. The modality-only and degradation-only contrastive variants reach 31.6401 and 33.6737 dB. Neither exceeds the 34.1298 dB classification-supervised variant without contrastive learning, supporting joint use of the two relations rather than either alone. Continuous alignment reaches 33.9139 dB, suggesting that quantized adaptation contributes even though unfolding uses continuous features. Some variants slightly exceed the full model on BraTS2021, so these effects are not uniform across datasets.

\section{Conclusion}
We presented MoDeFold, a unified unfolding framework that jointly accounts for modality-dependent anatomical content and heterogeneous degradations in medical image restoration. Our core insight is to use the modal-degradation prior to enhance modality-specific content features, then combine the enhanced features with the modal-degradation prior to jointly control the unfolding process. The Modal-Degradation Embedder learns a joint embedding through contrastive learning and uses it to modulate content features supervised by clean quantized references. Content--embedding fusion combines the enhanced features with this token to condition the shared unfolding updates. Experiments on our benchmark and the AMIR benchmark evaluate this strategy under all-in-one and one-by-one settings, while ablations support the complementary roles of the priors and their fusion. These findings highlight joint modeling of content, modality, and degradation as a means of adapting deep unfolding to heterogeneous medical observations.

\subsection*{AI use statement}

In this work, we used generative AI tools for drafting parts of the manuscript, editing the paper to improve readability and language, polishing the text, translating content, creating or modifying scientific figures or images, and formatting references.
We have not used generative AI tools for generating synthetic data sets, developing theoretical models or conceptual frameworks, formulating mathematical claims, proving mathematical claims, proposing or refining hypotheses, designing or providing feedback on research methodology or experiments, implementing methods, or interpreting results.
We have reviewed all AI-assisted work. Specifically, all AI-generated text was checked for factual accuracy and potential plagiarism through a manual literature survey; all AI-assisted figures were verified and corrected by the authors to ensure they accurately represent the underlying data and methodology; and all AI-generated code was verified and tested for correctness by the authors.
We take responsibility for the final content of this work, including text, claims, or artifacts produced with the aid of generative AI.

\bibliography{references}
\bibliographystyle{iclr2027_conference}

\clearpage
\appendix
\section{Modal-Degradation Embedder Implementation}
\label{sec:supp_extractor}

The Modal-Degradation Embedder $E_{\mathrm{md}}$ has a convolutional stem and two downsampling layers with channel widths 24, 48, and 96, followed by 16 residual blocks. Global average pooling and an MLP with widths $96\rightarrow1024\rightarrow1024\rightarrow1024\rightarrow256$ produce the joint image-level token $g$. Restoration consumes this continuous token rather than a predicted class.

Both contrastive objectives in Eq.~\ref{eq:degradation_contrast} act on the same normalized token, with temperature 0.07 and unit weights. Modality positives share $m_i$, whereas degradation positives share $d_i$; different corresponding labels define negatives. Thus, a pair may be positive for one objective and negative for the other. All non-anchor samples enter each denominator, and anchors without positives are excluded from that objective's average; an empty valid-anchor set gives zero loss. Modality labels identify the imaging modality, not the dataset. Auxiliary degradation and modality classifiers are trained with cross-entropy, each with unit weight in the current implementation. Their accuracies are reported separately and do not directly measure clustering of the token space. The pretrained embedder is frozen during content adaptation and unfolding training.

The manuscript's main training protocol pretrains $E_{\mathrm{md}}$ for 50 epochs on the eight-dataset, four-degradation collection described in Appendix~\ref{sec:supp_degradation_settings}. The shorter diagnostic run used for Fig.~\ref{fig:prior_attention_probe} is specified separately below.

\section{Multi-Scale VQVAE Implementation}
\label{sec:supp_vqvae}

The multi-scale VQVAE starts from VARSR~\citep{qu2025visual} weights pretrained on natural images and retains its encoder, decoder, and a shared 4096-entry codebook with 32-dimensional latent features. Multi-scale residual quantization represents coarse structure and successive residual details. The same vocabulary is used across modalities rather than constructing an independent codebook for every task.

After the encoder projection, a known modality selects a residual adapter consisting of two bias-free $1\times1$ convolutions with a 16-channel bottleneck. Its learnable residual scale is initialized to zero. This produces the modality-adapted spatial feature $h_m$, into which the degradation token is injected before multi-scale quantization.

The frozen embedder processes the same degraded image to obtain $g\in\mathbb{R}^{256}$. Layer normalization and a linear projection to 64 dimensions produce two 32-dimensional vectors, $\gamma(g)$ and $\beta(g)$. Broadcasting them spatially gives $c=(1+\gamma(g))\odot h_m+\beta(g)$ in Eq.~\ref{eq:content_condition}. The token adjusts codebook queries rather than becoming an extra codebook entry. Zero-initialized projection weights and biases make the initial modulation an identity mapping. The adapter handles modality-level appearance, while token conditioning provides image-dependent adjustment.

The degraded and clean paths share the VQVAE and modality adapters, but only the degraded path receives token modulation. Their accumulated quantized representations are aligned using Eq.~\ref{eq:clean_code_alignment}, with the clean target detached from the alignment gradient. Both reconstruction paths use the clean image as the target. Reconstruction, VQ consistency, clean-code alignment, and an auxiliary adversarial objective supervise adaptation. In the main protocol, this stage runs for 50 epochs on the same eight-dataset collection, optimizing the adapters and token-conditioned affine layers while freezing the shared encoder, decoder, codebook, and embedder.

Token modulation remains active during unfolding training and inference. The degraded observation is encoded, modality-adapted, and modulated by $g$ to produce the continuous content feature $c$, which is passed to the prior fusion module rather than quantized and decoded into an intermediate image. The adapters and token-conditioned affine layers continue to be optimized during unfolding training, while the shared VQVAE backbone and codebook remain frozen. The degradation token therefore participates in two successive steps. It first modulates modality-specific content features within the multi-scale VQVAE, with clean quantized references supervising the enhanced representation. The content--degradation fusion block then combines $c$ with the same token $g$ to generate $p$, through which both representations jointly control unfolding.

\section{Unfolding Implementation}
\label{sec:supp_unfolding}
\label{sec:supp_experimental_settings}

A $1\times1$ projection maps the spatial content feature into the fusion space. Four residual modulation blocks generate channel-wise scales and shifts from the normalized degradation token and transform the conditioned content using a depthwise $3\times3$ convolution, GELU, and a pointwise convolution. Global pooling and an MLP produce the shared 256-dimensional condition $p$. This condition combines the enhanced modality-specific content features and the degradation prior and is reused throughout reconstruction.

At resolution $k$, let $x^{(k-1)}$ and $y_k$ denote the estimate and observation features with $C_k$ channels. CD-GDM constructs the prompt
\begin{equation}
P_k=\operatorname{Broadcast}(\operatorname{MLP}_k(p))+W_k^{\mathrm{ctx}}*y_k,
\label{eq:supp_spatial_prompt}
\end{equation}
where $W_k^{\mathrm{ctx}}$ is a bias-free $1\times1$ convolution. The MLP maps the 256-dimensional condition through a hidden width $\max(256,C_k)$ and GELU to $C_k$ channels. Thus, the prompt retains the feature channel width rather than passing through a narrow channel bottleneck. The broadcast term supplies global prior conditioning, while the projected observation features supply spatial context.

Queries and values come from the estimate feature, and keys come from $P_k$, using pointwise and depthwise convolutions. Within each of two heads, queries and keys are normalized over spatial positions. Their dot products, multiplied by a learned per-head scale and passed through row-wise softmax, produce a channel-attention matrix of size $(C_k/2)\times(C_k/2)$. Weighted values are projected to predict the observation feature. This is channel attention, not a matrix of pixel-to-pixel probabilities, and the learned mapping does not select from physical degradation matrices.

Subtracting the observation feature produces the data residual. A Restormer-style multi-DConv head transposed attention (MDTA) module~\citep{zamir2022restormer} maps this residual back into the estimation space. Its output, scaled by the learned step size $\rho_k$, is subtracted from the current estimate to obtain $z^{(k)}$. The back-mapping $\mathcal{B}_k$ is independently learned. For a nonlinear forward mapping, an exact fidelity gradient would involve its Jacobian transpose; we do not impose this constraint. The stage is therefore a learned PGD-inspired update rather than an exact gradient step for Eq.~\ref{eqn:map}.

\begin{figure}[t]
\centering
\includegraphics[width=\linewidth]{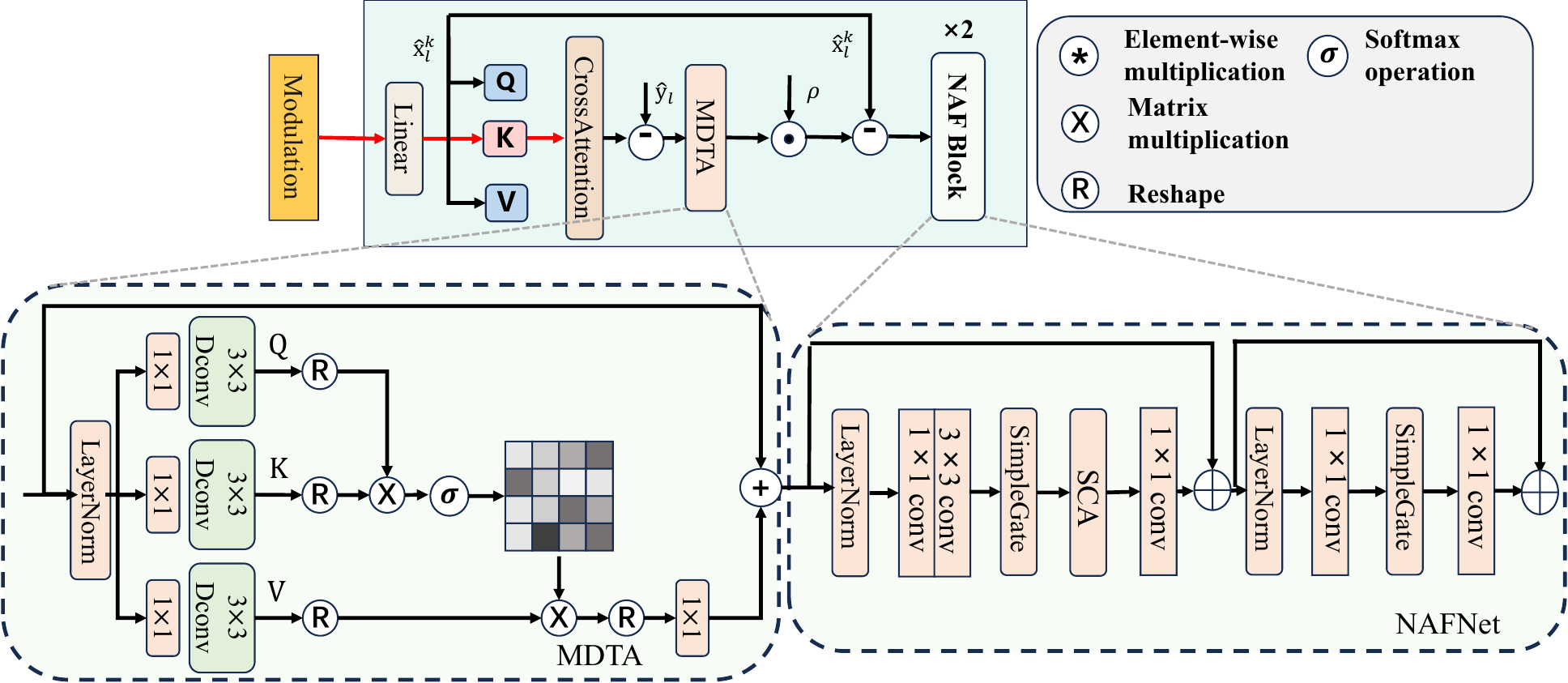}
\caption{Detailed components in each unfolding stage. Prior-conditioned cross-attention predicts the observation feature, and MDTA back-projects the residual for a learned correction with step size $\rho_k$. A NAFNet-based PMM then approximates the proximal map. The $\times2$ annotation denotes separate low- and high-frequency proximal networks with no shared parameters.}
\label{fig:supp_unfolding}
\end{figure}

As illustrated in Fig.~\ref{fig:supp_unfolding}, the PMM refines the corrected feature $z^{(k)}$ using NAFNet-based residual blocks~\citep{chen2022simple} to approximate the proximal map. Each block combines a local convolutional path with SimpleGate and simplified channel attention (SCA), followed by a gated channel-mixing path. SimpleGate multiplies two channel groups element-wise, while SCA reweights channels using globally pooled features. Both paths use residual connections. Prior guidance reaches the PMM through the corrected feature, without a separate prompt input. Algorithm~\ref{alg:unfolding_stage} summarizes the conditional update.

A Haar transform separates the input into LL, containing low-pass responses along both axes, and LH, HL, and HH, containing a high-pass response along one or both axes. The three high-frequency bands are concatenated. Two independently parameterized hierarchical unfolding networks process LL and the concatenated high-frequency bands, respectively, before inverse Haar reconstruction. The $\times2$ annotation in Fig.~\ref{fig:supp_unfolding} denotes the two separately parameterized NAFNet-based proximal networks for these low- and high-frequency branches, not two successive NAFBlocks within a stage. Both branches receive the same condition $p$ but share neither GDM nor PMM parameters.

Unfolding training uses AdamW for up to 300,000 updates, optimizing the unfolding network, prior fusion, and content adapters while freezing the degradation extractor and shared VQVAE backbone. Evaluation uses complete grayscale slices resized to $256\times256$, without random test-time crops. PSNR and SSIM are computed per image on normalized $[0,1]$ outputs in FP32, then averaged within each dataset. SSIM uses an $11\times11$ Gaussian window with standard deviation 1.5 and padding 5. Overall benchmark averages are unweighted dataset means. AMIR additionally reports RMSE following its evaluation convention.

\begin{algorithm}[htbp]
\caption{Dual-prior conditioning and one unfolding-stage update}
\label{alg:unfolding_stage}
\begin{algorithmic}[1]
\REQUIRE Observation $y$, modality $m$, current estimate feature $x^{(k-1)}$, corresponding observation feature $y_k$
\STATE $g \gets E_{\mathrm{md}}(y)$; $c \gets E_{\mathrm{cont}}(y;m,g)$
\STATE $p \gets \mathcal{M}(c,g)$ \COMMENT{Computed once and reused across stages}
\STATE $P_k \gets \operatorname{Broadcast}(\operatorname{MLP}_k(p))+W_k^{\mathrm{ctx}}*y_k$
\STATE $Q_k,V_k \gets \operatorname{Project}_{QV,k}(x^{(k-1)})$
\STATE $K_k \gets \operatorname{Project}_{K,k}(P_k)$
\STATE $A_k \gets \operatorname{Softmax}\bigl(t_k\,\operatorname{Norm}(Q_k)\operatorname{Norm}(K_k)^\top\bigr)$
\STATE $\widehat{y}_k \gets \operatorname{Project}_{out,k}(A_kV_k)$
\STATE $r_k \gets \widehat{y}_k-y_k$
\STATE $z^{(k)} \gets x^{(k-1)}-\rho_k\,\operatorname{MDTA}_k(r_k)$
\STATE $x^{(k)} \gets \operatorname{NAFBlocks}_k(z^{(k)})$
\RETURN $x^{(k)}$
\end{algorithmic}
\end{algorithm}

Here, $y_k$ is the feature representation of $y$ at the current resolution. Queries and keys are normalized over spatial positions, and softmax acts over key channels within each attention head. The projection steps include the pointwise and depthwise convolutions described above. The pseudocode describes a local stage; resolution changes and encoder--decoder skip connections follow the hierarchical network in Fig.~\ref{fig:overview}.

\paragraph{Attention-conditioning diagnostic.}
Fig.~\ref{fig:prior_attention_probe} uses a separate four-dataset run configured for 10 epochs each of embedder pretraining, content adaptation, and unfolding training; the figure uses the saved third unfolding epoch, not the final checkpoint of the main protocol. One test example per dataset is selected nearest the median full-model PSNR within a fixed eight-example subset, without selecting for intervention effects. Each low- and high-frequency branch contains eight GDMs, giving 16 modules in execution order.

At each GDM, the estimate and observation inputs from the full-model forward pass are held fixed. Four interventions are evaluated without retraining: (i) \emph{No content input}: use $\mathcal{M}(0,g)$; (ii) \emph{No MD guidance}: bypass token modulation in the content encoder and use $\mathcal{M}(c_{\mathrm{raw}},0)$; (iii) \emph{Zero condition}: set $p=0$; and (iv) \emph{No spatial context}: omit $W_k^{\mathrm{ctx}}*y_k$ in Eq.~\ref{eq:supp_spatial_prompt} while retaining full prior conditioning. Here, $c_{\mathrm{raw}}$ retains modality adaptation but excludes token modulation. Zeroing an input does not remove learned biases; in particular, $p=0$ still retains the prompt MLP's biases and observation-context branch. These interventions isolate local responses rather than propagating an altered trajectory through all subsequent layers.

For attention $A_k$ and correction $u_k=\rho_k\mathcal{B}_k(\widehat{y}_k-y_k)$, the plotted relative change is
\begin{equation}
\Delta_k(T)=100\frac{\lVert T_k^{\mathrm{int}}-T_k^{\mathrm{full}}\rVert_F}{\lVert T_k^{\mathrm{full}}\rVert_F+\epsilon},\qquad T\in\{A,u\}.
\label{eq:supp_attention_sensitivity}
\end{equation}
Attention metrics use all heads. The horizontal axis follows GDM execution order; the vertical axis uses a symmetric logarithmic scale. Percentages quoted in the main text average the 16 module-wise changes for the illustrated example, not a dataset-wide population. Larger values indicate stronger conditioning sensitivity, not better restoration or greater performance loss. The spatial-context intervention is also not a retrained comparison with the earlier narrow-projection architecture.

\section{Datasets and Degradation Simulation}
\label{sec:supp_degradation_settings}
\label{sec:supp_dataset}

For the four-dataset quantitative benchmark reported in Tables~\ref{tab:ours_all_in_one}--\ref{tab:prior_ablation}, the training/validation/test ratio is 7:1:2. Only training partitions enter embedder pretraining and VQVAE content adaptation; validation and test images from the four evaluation datasets are excluded from these stages and from unfolding training. Degraded observations are generated offline and fixed across methods.

We use the two-dimensional images distributed through IMed-361M~\citep{DBLP:conf/cvpr/ChengF0WLWLYCLS25}, including ACDC cardiac MRI~\citep{bernard2018deep}, BraTS2021 brain MRI~\citep{baid2021rsna}, COVID19CTscans thoracic CT~\citep{ma2021towards}, and HCC-TACE-Seg abdominal CT~\citep{moawad2021hcc}. Reference slices serve as HQ targets. These data cover modality-dependent anatomy as well as different corruption conditions within CT.

For ACDC and BraTS2021, a two-dimensional FFT is applied to each reference slice. We retain the central 12.5\% of coefficients along each spatial axis, zero the remaining coefficients, and invert the transform. Separately, the reference is downsampled to 12.5\% of its width and height and bicubically upsampled to its original size. The Fourier reconstruction and resampled image are combined with weights 0.25 and 0.75 and clipped to $[0,1]$. Both MRI datasets use this setting. This is an image-based resolution simulation rather than reconstruction from acquired raw k-space.

Normalized reference intensities are scaled by 3.0 and mapped to transmission values through an exponential attenuation model. Poisson counts with photon-budget parameter $I_0$ are converted back through a negative logarithm and rescaled, followed by additive Gaussian noise. COVID19CTscans uses $I_0=1800$ and Gaussian standard deviation 0.035. HCC-TACE-Seg uses $I_0=1500$ and standard deviation 0.04, with ten randomly oriented, spatially localized sinusoidal streak components. The combined streak pattern is normalized and scaled to amplitude 0.06, and the final observation is clipped to $[0,1]$. This is an image-domain approximation, not a projection-domain CT acquisition model.

We follow AMIR~\citep{yang2024amir} for MRI super-resolution, CT denoising, and PET synthesis using IXI MRI~\citep{ixi_dataset}, AAPM-Mayo CT~\citep{mccollough2017AAPM}, and paired low-/full-dose PET data. Its task definitions and preprocessing are retained; the synthetic corruptions above apply to our benchmark, not to AMIR.

Prior pretraining uses eight datasets: ACDC, BraTS2021, COVID19CTscans, FLARE22, HCC-TACE-Seg, MMWHS\_CT, MMWHS\_MR, and PAPILA. Both $E_{\mathrm{md}}$ and $E_{\mathrm{cont}}$ use this collection, covering Gaussian noise, Poisson--Gaussian noise, Poisson--Gaussian noise with directional streaks, and low resolution. End-to-end unfolding and the four-dataset quantitative benchmark use only ACDC, BraTS2021, COVID19CTscans, and HCC-TACE-Seg under the three settings specified above; both MRI datasets share the low-resolution setting. The additional four datasets are used only for prior pretraining, not end-to-end restoration training. Baselines use the same four restoration datasets and splits for end-to-end training under their published procedures; methods requiring prior pretraining, including VLU-Net, also use the eight-dataset collection for their prior extraction stages. The end-to-end epoch schedule is matched, while total compute differs across methods.

Fig.~\ref{fig:overall_motivation} visualizes the eight-dataset collection. Colors in panels titled ``Modality'' denote dataset identity, not eight distinct imaging modalities; degradation colors denote the four corruption categories. Dataset-colored separation should therefore not be interpreted as independent evidence of modality--degradation disentanglement.

\clearpage
\section{One-by-One Results on the AMIR Benchmark}
\label{sec:supp_amir_single}

Table~\ref{sigletask} reports task-specific results for MRI super-resolution, CT denoising, and PET synthesis.

MoDeFold achieves the highest PSNR and lowest RMSE across all three tasks, exceeding the strongest competing PSNR by 0.21, 0.18, and 0.35 dB for MRI, CT, and PET, respectively. It also achieves the highest SSIM on MRI and PET. On CT, its SSIM of 0.919 is slightly below MRED-Net's 0.920, despite lower reconstruction error. The largest PSNR gain occurs in PET synthesis, while the MRI results show improvements in both intensity accuracy and structural similarity. These results complement the all-in-one evaluation, showing that the dual-prior unfolding framework remains effective when trained separately for individual restoration tasks.

\begin{table}[H]
\centering
\caption{One-by-one restoration on the AMIR benchmark. Per-task baselines and measurements are retained from the original comparison.}
\label{sigletask}
\renewcommand{\arraystretch}{1.1}
\setlength{\tabcolsep}{2pt}
\resizebox{\textwidth}{!}{%
\begin{tabular}{c ccc p{0.2cm} c ccc p{0.2cm} c ccc}
\toprule
\multirow{2}{*}{Method} & \multicolumn{3}{c}{MRI Super-Resolution} && \multirow{2}{*}{Method} & \multicolumn{3}{c}{CT Denoising} && \multirow{2}{*}{Method} & \multicolumn{3}{c}{PET Synthesis} \\
\cmidrule(lr){2-4} \cmidrule(lr){7-9} \cmidrule(lr){12-14}
 & PSNR$\uparrow$ & SSIM$\uparrow$ & RMSE$\downarrow$ && & PSNR$\uparrow$ & SSIM$\uparrow$ & RMSE$\downarrow$ && & PSNR$\uparrow$ & SSIM$\uparrow$ & RMSE$\downarrow$ \\
\midrule
DAGAN    & 30.55 & 0.919 & 34.087 && EDCNN    & 33.19 & 0.911 & 8.943 && DCNN      & 36.27 & 0.924 & 0.095 \\
SwinMR   & 30.93 & 0.925 & 32.734 && DML\_CT  & 33.22 & 0.912 & 8.903 && CycleWGAN & 36.62 & 0.929 & 0.091 \\
SDAUT    & 30.96 & 0.926 & 32.593 && CTformer & 33.25 & 0.913 & 8.897 && ARGAN     & 36.73 & 0.941 & 0.090 \\
MambaIR  & 31.77 & 0.937 & 29.837 && DenoMamba & 33.53 & 0.915 & 8.612 && DRMC      & 36.00 & 0.935 & 0.100 \\
PGASR & 32.03 & 0.94 & 26.32 && MRED-Net & 33.62 & 0.92 & 8.42 && VLU-Net & 37.12 & 0.940 & 0.088 \\
\textbf{MoDeFold} & 32.24 & 0.945 & 25.864 && \textbf{MoDeFold} & 33.80 & 0.919 & 8.360 && \textbf{MoDeFold} & 37.47 & 0.947 & 0.086 \\
\bottomrule
\end{tabular}%
}
\end{table}

\section{Frequency Decomposition Ablation}
\label{sec:supp_frequency_ablation}
The Haar split uses separately parameterized low- and high-frequency unfolding branches. To examine its capacity cost, we trained a variant without frequency splitting while retaining the same priors and conditioning. This variant has 28M parameters, fewer than R2R's 30M, and exceeds R2R by 0.8207 dB in average PSNR. The full 49M model gains a further 0.3052 dB.

\begin{table}[H]
\centering
\caption{Frequency decomposition and model size. Entries are PSNR / SSIM.}
\label{tab:supp_frequency_ablation}
\setlength{\tabcolsep}{4pt}
\resizebox{\textwidth}{!}{%
\begin{tabular}{lcccccc}
\toprule
Method & Params & ACDC & COVID19CTscans & HCC-TACE-Seg & BraTS2021 & Average \\
\midrule
R2R & 30M & 26.2389 / 0.7008 & 34.8370 / 0.9499 & 43.1277 / 0.9673 & 30.5578 / 0.9058 & 33.6904 / 0.8810 \\
MoDeFold without frequency split & 28M & 27.3298 / 0.7802 & 35.7321 / 0.9698 & 43.9812 / 0.9810 & 31.0012 / 0.9089 & 34.5111 / 0.9100 \\
MoDeFold full & 49M & 27.6824 / 0.7831 & 36.0758 / 0.9700 & 44.3118 / 0.9829 & 31.1950 / 0.9112 & 34.8163 / 0.9118 \\
\bottomrule
\end{tabular}%
}
\end{table}

\end{document}